\documentclass[10pt,journal,letterpaper]{IEEEtran}
\usepackage[margin=1in]{geometry}
\usepackage{xcolor}
\usepackage{cite}
\usepackage{amsmath,amssymb}
\usepackage{graphicx}
\usepackage{pgfplots}
\pgfplotsset{compat=1.18}
\usetikzlibrary{arrows.meta}
\usepackage{booktabs}
\usepackage{algorithmic}
\usepackage{array}
\usepackage{tabularx}
\usepackage{multirow}
\usepackage{makecell}
\usepackage{pifont}
\usepackage{textcomp}
\usepackage{placeins}
\usepackage{microtype}
\usepackage[nocheckfootnote]{flushend}
\newif\ifFedNAPReviewColors
\FedNAPReviewColorsfalse
\AtBeginDocument{\ifFedNAPReviewColors\else\renewcommand{\FedNAPIntroColor}{black}\fi}
\usepackage[hidelinks]{hyperref}
\newcounter{algorithm}

\newcolumntype{Y}{>{\raggedright\arraybackslash}X}

\title{FedNAP: Nuisance-Aware Federated Preference Learning for LLM Alignment}
\author{Jiachao Zhang and Lingfan Tan%
\thanks{Jiachao Zhang and Lingfan Tan contributed equally to this work. Corresponding author: Jiachao Zhang.}%
\thanks{Jiachao Zhang and Lingfan Tan are with Nanjing Institute of Technology, Nanjing, China (e-mail: zhangjc07@njit.edu.cn).}}
\hypersetup{pdftitle={FedNAP: Nuisance-Aware Federated Preference Learning for LLM Alignment}, pdfauthor={Jiachao Zhang, Lingfan Tan}, pdfsubject={}, pdfkeywords={}}
\providecommand{\FedNAPIntroColor}{black}
\newcommand{\FedNAPRevision}[1]{#1}
\begin{document}
\bstctlcite{tifs:bstcontrol}
\maketitle
\raggedbottom
\begin{abstract}
Federated preference learning aligns large language models with preference comparisons held by different clients. Response attributes such as length can correlate differently with preferences across clients. These comparisons stay local during federated selector training. Grouping clients by prediction loss can overlook these differences because similar losses can arise from reliance on different cues. \FedNAPRevision{FedNAP groups clients by attribute--preference associations and applies niche-specific regularization during local selector training via gradient reversal with frozen attribute heads. It aggregates updates within each niche and fuses calibrated elite-selector scores to label and weight pairs for direct preference optimization. Under reference-first Auto-J evaluation on TLDR, FedNAP has a higher strict win-rate point estimate than FedBis in all six selector--policy settings. With Qwen2-0.5B selectors and a Gemma-2B policy, FedNAP reaches 85.14\%, compared with 82.63\% for FedBis.} On AlpacaEval, FedNAP has the highest point estimate in four of six settings, and all 18 paired intervals include zero. In a fixed-threshold TLDR replay, two-bit niche codes reproduce all 53 client assignments. Given other clients' descriptors and codes, a passive observer estimates the target's descriptors more accurately when it can see the target code.
\end{abstract}


\section{Introduction}

\suppressfloats[t]
\begin{figure}[t]
\centering
\includegraphics[width=\columnwidth,pagebox=cropbox]{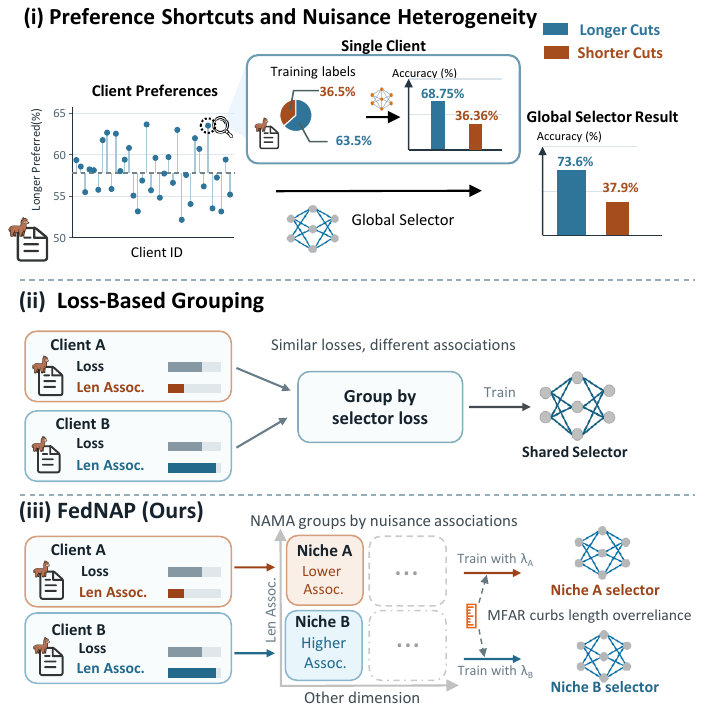}
\caption{Length preference heterogeneity and selector grouping. \textbf{(i)} Length preferences vary across TLDR clients. Longer Cuts and Shorter Cuts denote pairs in which the
annotated preferred summary is longer or shorter than
the rejected summary, respectively. The global selector is less accurate on Shorter Cuts. \textbf{(ii)} Loss-based grouping merges clients with similar losses despite different length–preference associations (Len Assoc.). \textbf{(iii)} NAMA assigns clients to niches using attribute–preference associations, with length shown as one descriptor dimension. During local selector training, MFAR uses niche-specific regularization strengths to curb overreliance on length.}
\label{fig:motivation}
\end{figure}

{\color{\FedNAPIntroColor}\IEEEPARstart{A}{ligning} large language models (LLMs) with human preferences helps them follow user intent and provide useful, safe responses~\cite{dai2023saferlhf}. Reinforcement learning from human feedback (RLHF) uses a learned reward model to guide policy optimization, while direct preference optimization (DPO) trains the policy directly on preference comparisons~\cite{ouyang2022training,rafailov2023direct}. These comparisons are often distributed across clients and may contain sensitive information~\cite{fedbiscuit}. Federated learning (FL)~\cite{mcmahan2017communication} enables clients to learn from them without sharing individual comparisons. However, the relationship between response attributes and human preferences can vary across clients. For example, a selector trained on clients where longer responses are often preferred may favor length even when a shorter response better serves the user.

Prior work has explored how to learn from heterogeneous client preferences in federated settings. FedDPO~\cite{ye2024openfedllm} and FedRLHF~\cite{fan2024fedrlhf} optimize local policies using preference losses and feedback-based rewards, respectively. FedBiscuit~\cite{fedbiscuit} decouples preference modeling from policy optimization, groups clients by prediction loss, and trains a binary preference selector for each group. However, prediction loss alone reveals little about the cues a selector uses. Two clients can have similar prediction losses under the same selector even when response length is associated with their preference labels to different degrees. Loss-based grouping can place these clients in the same group, as illustrated in Fig.~\ref{fig:motivation}(ii).

\FedNAPRevision{Figure~\ref{fig:motivation} shows that the Qwen2-0.5B selector trained with FedBis reaches 73.6\% accuracy when annotators prefer the longer summary and 37.9\% when they prefer the shorter one. This gap suggests that the selector may rely too heavily on length. The client plot also shows that length and preference labels are associated to different degrees across clients. We call this variation \textbf{nuisance heterogeneity}. Length can reflect a genuine preference for brevity or detail, yet a shared selector may treat it as a general cue when it is predictive for only some clients.}

\FedNAPRevision{Nuisance heterogeneity motivates grouping clients by the attribute--preference associations observed in their local comparisons. Inspired by MAP-Elites~\cite{mouret2015illuminating}, we assign each group a niche in a descriptor space. This lets each niche use its own regularization strengths and retain a selector for downstream preference optimization.}

\FedNAPRevision{In FedNAP, Nuisance-Aware MAP-Elites Aggregation (NAMA) uses the client descriptors to assign niches and set the strength of Multi-Factor Adversarial Regularization (MFAR). During local training, MFAR reverses gradients from frozen attribute heads to curb overreliance on cues such as response length and lead overlap. NAMA aggregates the resulting updates within each niche and exports one elite selector per niche. Calibrated Preference Fusion (CPF) calibrates and combines their scores to assign preference labels and confidence weights for server-side DPO. A niche code narrows the possible values of the client descriptors that determine it. We measure the resulting exposure of local preference statistics in a fixed-threshold replay.}
}

Our main contributions are as follows.
{
\begin{itemize}
    \item \textbf{Nuisance heterogeneity.} We identify nuisance heterogeneity in federated preference learning, where client-specific associations between nuisance attributes and preference labels may encourage reliance on spurious preference shortcuts, motivating client-aware regularization.
    \item \textbf{FedNAP framework.} \FedNAPRevision{We couple niche-specific regularization and aggregation with calibrated fusion of the resulting elite selectors. The fused scores determine the labels and weights used for policy training.}
    \item \textbf{Empirical evaluation.} \FedNAPRevision{We evaluate FedNAP on TLDR summarization and SHP-based question answering. On TLDR, the Qwen2-0.5B selector and Gemma-2B policy configuration records a strict Auto-J win rate of 85.14\%, compared with 82.63\% for FedBis.}
    \item \textbf{Routing disclosure.} We quantify how access to a target client's niche code affects descriptor estimation error in a fixed-threshold TLDR replay.
\end{itemize}}

\section{Related Work}
\label{sec:related}

\noindent\textbf{Federated Preference Learning.}
OpenFedLLM~\cite{ye2024openfedllm} supports federated instruction tuning and alignment, and FedRLHF~\cite{fan2024fedrlhf} coordinates policy updates using personalized rewards. Spadea and Seneviratne~\cite{spadea2025federated} compare federated KTO and DPO. FedPDPO~\cite{zhu2026fedpdpo} combines shared adapters with client-specific heads. FIRM~\cite{nourzad2025firm} regularizes local training for conflicting objectives, and FedGD~\cite{kim2026fedgd} learns a reward-model initialization with group-debiased sampling and personalizes it through local fine-tuning.

FedBis and FedBiscuit~\cite{fedbiscuit} use binary selectors to label pairs for policy optimization. FedBiscuit groups clients by prediction loss and combines selectors by majority vote. FedNAP uses attribute--preference associations for grouping and regularization, then fuses calibrated scores.

\noindent\textbf{Robust Reward Modeling.}
Reward models can learn to favor response length, formatting, or style when these attributes correlate with preference labels. CARD~\cite{ng2025debiasing} recovers preference-relevant latent variables, and CausalRM~\cite{yang2026causalrm} separates contextual representations into causal and non-causal components. CROME~\cite{srivastava2026crome} constructs rubric-guided causal and neutral augmentations. PRISM~\cite{ye2025prism} learns group-invariant kernels to reduce reliance on shortcuts. ArmoRM~\cite{wang2024armorm} combines interpretable reward objectives with a learned gating mechanism.

Gradient reversal~\cite{ganin2016domain} couples preference prediction with an objective that discourages the encoder from retaining cues used by the frozen attribute heads. MFAR sets the strength of gradient reversal separately for each attribute and niche.

\noindent\textbf{Preference Diversity and Aggregation.}
Clustered and mixture-based federated methods use multiple models to represent heterogeneous client data. In federated skeletal action recognition, Fed-C\&E handles heterogeneity through client-side data condensation and server-side expansion~\cite{gong2026fedce}. IFCA~\cite{ghosh2020ifca} alternates between client assignment and group-model updates. FedEM~\cite{marfoq2021fedem} models local distributions as mixtures of shared components. In quality-diversity optimization, MAP-Elites maintains an elite in each niche of a descriptor space~\cite{mouret2015illuminating}. QDHF~\cite{ding2024qdhf} learns diversity metrics from human feedback, and CycleQD~\cite{kuroki2025cycleqd} applies quality-diversity optimization to language-model skill acquisition. FedNAP organizes niche-specific selectors by client attribute--preference descriptors and uses them to supervise a shared downstream policy.

CPF calibrates the elite-selector scores by temperature scaling~\cite{guo2017calibration} and considers logistic stacking~\cite{wolpert1992stacked} to combine them.

\noindent\textbf{Information Exposure in Federated Learning.}
Privacy analyses of federated optimization distinguish what passive participants and eavesdroppers observe~\cite{yu2025provableprivacy}. EGIA studies input reconstruction from gradients exposed to an external observer~\cite{liang2023egia}. ProVFL studies inference of distribution-level properties from intermediate outputs in vertically partitioned learning~\cite{bai2025provfl}. Our analysis examines the client-level nuisance statistics revealed by fixed-threshold routing codes in an offline replay.

\section{Method}
\label{sec:method}
\begingroup

\subsection{Problem Formulation}
\label{sec:prelim}

In a federation of $M$ clients, client $m$ holds a local dataset
$\mathcal D_m=\{(x_i,y_i^A,y_i^B,c_i)\}$. Here $x_i$ is the input,
$y_i^A$ and $y_i^B$ are candidate responses, and $c_i\in\{0,1\}$ is 1
when B is preferred and 0 when A is preferred. For a comparison
$q_i=(x_i,y_i^A,y_i^B)$, a binary selector with parameters $\theta$
outputs logits $\mathbf s_\theta(q_i)$. For each comparison, we add an
example with the response order swapped and the label inverted. The
augmented dataset is $\widetilde{\mathcal D}_m=\{(q_i,c_i)\}_{i=1}^{N_m}$.
For a batch $\mathcal B_m\subseteq\widetilde{\mathcal D}_m$, the local
preference loss is
\begin{equation}
\mathcal L_{\mathrm{pref},m}(\theta;\mathcal B_m)
=\frac{1}{|\mathcal B_m|}\sum_{(q_i,c_i)\in\mathcal B_m}
\operatorname{CE}\bigl(\mathbf s_\theta(q_i),c_i\bigr).
\label{eq:preference_loss}
\end{equation}

NAMA uses each client's descriptor to assign a niche and its MFAR coefficients (Fig.~\ref{fig:overview}). The server aggregates client updates within each niche. From pairs $\mathcal U$ generated by a pretrained model, CPF uses calibrated elite-selector scores to construct the weighted preferences $\widehat{\mathcal D}$ for training the server policy $\pi_\phi$.

Clients send trainable parameters, sample counts, and aggregate descriptors. The server supplies separate labeled panels for head pretraining ($\mathcal D_{\mathrm{pre}}$), selector monitoring ($\mathcal V_{\mathrm{fit}}$), and fusion calibration ($\mathcal V_{\mathrm{cal}}$).

\begin{figure*}[t]
\centering
\includegraphics[width=\textwidth,trim=22bp 170bp 180bp 4bp,clip]{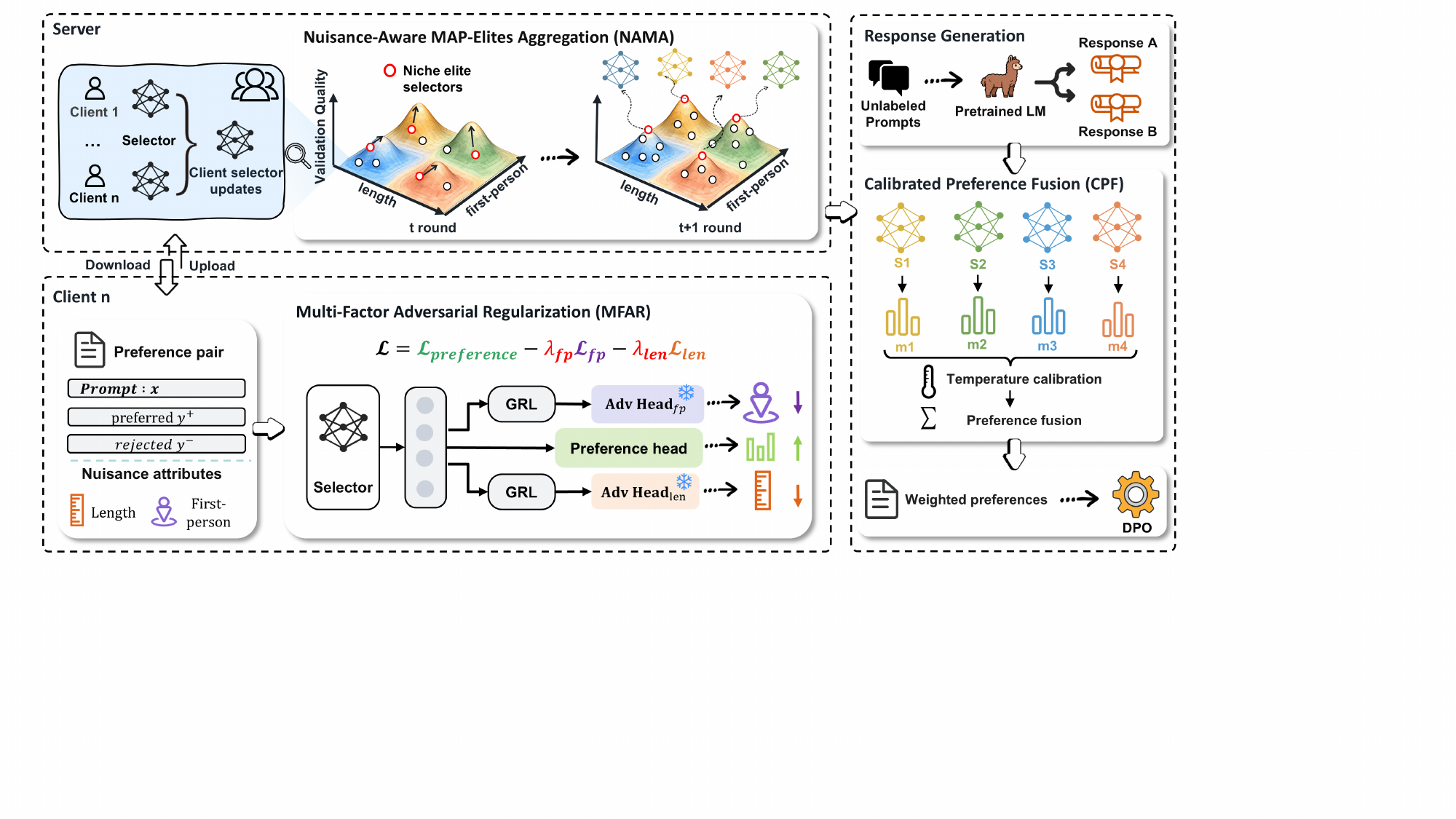}
\caption{FedNAP training pipeline. MFAR regularizes local
selectors, NAMA aggregates updates within each niche, and
CPF labels and weights candidate pairs for server-side DPO.
For SHP, the displayed factor-specific coefficients incorporate the global adversarial weight in Eq.~\eqref{eq:local_objective}.}
\label{fig:overview}
\end{figure*}

\subsection{Multi-Factor Adversarial Regularization}
\label{sec:adv}

Let $y_w$ and $y_l$ denote the human-preferred and rejected responses ($y^+$ and $y^-$ in Fig.~\ref{fig:overview}). For factor $j$, $t_{i,j}=1$ if the preferred response exhibits the attribute more strongly under the rule in Section~\ref{sec:cue-rules}, and $t_{i,j}=0$ otherwise. Each head receives features in preferred--rejected order, so swapping the positions of A and B leaves its input and target unchanged.

Let $h_{i,j}^{w}$ and $h_{i,j}^{l}$ denote the pooled representations of the preferred and rejected responses. The attribute head $g_{\psi_j}$ is an MLP with a sigmoid output. It takes the concatenated vector $z_{i,j}=[h_{i,j}^{w};h_{i,j}^{l};h_{i,j}^{w}-h_{i,j}^{l}]$ as input. Its loss is
\begin{equation}
\begin{aligned}
\mathcal L_j(\theta,\psi_j;\mathcal D)
&=\mathbb E_{i\sim\mathcal D}\!\left[
\operatorname{BCE}\bigl(g_{\psi_j}(z_{i,j}(\theta)),\widetilde t_{i,j}\bigr)
\right],\\
\widetilde t_{i,j}&=(1-\varepsilon)t_{i,j}+\varepsilon/2.
\end{aligned}
\label{eq:adv_bce}
\end{equation}
We pretrain the attribute heads on $\mathcal D_{\mathrm{pre}}$ with the encoder fixed at $\theta_{\mathrm{init}}$. During federated training, the head parameters stay frozen while attribute-loss gradients flow back to the encoder.

A gradient reversal layer (GRL)~\cite{ganin2016domain} passes features unchanged to frozen head $\psi_j^\star$ and multiplies the backward gradient by $-\lambda_{d,j}$, where $\lambda_{d,j}\geq0$ is the coefficient for factor $j$ in niche $d$. The resulting loss $\mathcal L_{\mathrm{adv},j}^d$ has forward value $\mathcal L_j(\theta,\psi_j^\star;\mathcal B_m)$. On batch $\mathcal B_m$, the local objective with global weight $\lambda_{\mathrm{adv}}\geq0$ is
\begin{equation}
\mathcal L_{\mathrm{local},m}^d
=\mathcal L_{\mathrm{pref},m}
+\lambda_{\mathrm{adv}}\sum_{j=1}^{J}\mathcal L_{\mathrm{adv},j}^d.
\label{eq:local_objective}
\end{equation}

For factor $j$, the encoder receives the attribute gradient scaled by $-\lambda_{\mathrm{adv}}\lambda_{d,j}$. The preference gradient keeps its original scale.

\subsection{Nuisance-Aware MAP-Elites Aggregation}
\label{sec:mapelites}

NAMA groups clients by how response attributes relate to their preference
labels. Each task uses $J=2$ nuisance factors and four niches, $\mathcal G=\{0,1\}^J$. Each niche has its own selector and GRL coefficients.

Let $u_{i,j}$ be the signed difference in factor $j$ between the preferred
and rejected responses in comparison $i$. We estimate client descriptors
with shrinkage over the $N_m=|\widetilde{\mathcal D}_m|$ augmented
comparisons and assign niches using per-dimension thresholds:
\begin{equation}
\begin{aligned}
b_{m,j}
&=\frac{\sum_{i=1}^{N_m}u_{i,j}+\kappa\mu_j}{N_m+\kappa},\\
d_m^{(r)}
&=\left(\mathbf{1}[b_{m,j}\geq\tau_j^{(r)}]\right)_{j=1}^{J}.
\end{aligned}
\label{eq:descriptor_shrinkage}
\end{equation}
For length, $u_{i,\mathrm{len}}=(\ell_i^+-\ell_i^-)/\max(1,\ell_i^++\ell_i^-)$, where $\ell_i^+$ and $\ell_i^-$ are the word counts of the preferred and rejected responses. The second factor is the preferred-minus-rejected difference in lead bigram precision against the first 50 post words for TLDR, or in first-person word density for SHP.
The coefficient $\kappa$ gives the prior $\mu_j$ more influence for clients with fewer comparisons. The server routes from its cache of continuous client descriptors. TLDR keeps the configured thresholds fixed. For SHP, the server sets the next round's thresholds to the coordinate-wise medians of the descriptor cache after finishing the current assignments. Niche $d$ uses $\lambda_{d,j}=\Lambda_{j,d_j}$.

All niches start from $\theta_0^d=\theta_{\mathrm{init}}$. In round $r$,
the server samples a common client set $\mathcal S_r$ and groups the
participants into $\mathcal S_r^d=\{m\in\mathcal S_r:d_m^{(r)}=d\}$.
Each participant receives its assigned selector $\theta_r^d$ and MFAR
configuration, then runs $K$ local optimizer steps to obtain $\theta_{r,K}^m$.
The first round uses the prescribed cold-start coefficients. Each sampled
client updates one selector, so all niches share the same participation budget.

For each niche with participating clients, the server averages their
trainable parameters uniformly. A niche with no participating clients
retains its previous selector:
\begin{equation}
\theta_{r+1}^d =
\begin{cases}
\frac{1}{|\mathcal S_r^d|}\sum_{m\in\mathcal S_r^d}\theta_{r,K}^m,
& |\mathcal S_r^d|>0,\\
\theta_r^d,&\text{otherwise}.
\end{cases}
\label{eq:cell_aggregation}
\end{equation}

The server evaluates each trained niche on $\mathcal V_{\mathrm{fit}}$ every fifth completed round. It keeps the checkpoint $e^d$ with the highest preference accuracy in niche $d$, with ties resolved in favor of the earlier checkpoint. Local training proceeds from the current aggregate. After round $R$, CPF calibrates and scores pairs with $\mathcal A=\{e^d:d\in\mathcal G\}$.

\subsection{Calibrated Preference Fusion}
\label{sec:fusion}

For a candidate pair $q=(x,y^A,y^B)\in\mathcal U$, final elite selector $e^d$ gives logits $(s_{d,A}(q),s_{d,B}(q))$ and the margin
$m_d(q)=s_{d,B}(q)-s_{d,A}(q)$. Before fusion, we calibrate each margin
to $\widetilde m_d(q)=m_d(q)/T_d$. We fit a positive temperature $T_d$ by minimizing
binary negative log-likelihood, using $\sigma(m_d(q)/T_d)$ as the
probability of preferring B~\cite{guo2017calibration}. The rescaling
leaves each selector's A/B decision unchanged.

We consider two fusion rules: client-count-weighted score summation
and L2-regularized logistic stacking~\cite{wolpert1992stacked}:
\begin{equation}
\begin{aligned}
z_{\mathrm{soft}}(q)
&=\sum_{d\in\mathcal G}n_d \widetilde m_d(q),\\
z_{\mathrm{stack}}(q)
&=b+\sum_{d\in\mathcal G}w_d \widetilde m_d(q).
\end{aligned}
\label{eq:stacker}
\end{equation}
Here $n_d$ is the client count for niche $d$ at selector export, and $w_d$ and $b$ are the
stacking coefficients and intercept. The selected fusion rule produces
the score $z(q)$ and label $\widehat c(q)=\mathbf1[z(q)\geq0]$,
where B is preferred when $\widehat c(q)=1$ and A otherwise.

We split $\mathcal V_{\mathrm{cal}}$ into five folds stratified by comparison
label. For each split, we fit the temperatures and stacking parameters on the
training folds. Mean held-out preference accuracy determines the fusion rule
and the L2 coefficient for stacking. We then refit the temperatures and any
selected stacking parameters on the full calibration panel before labeling
candidate pairs.

We compute the confidence in the assigned preference label as
$\rho(q)=|2\sigma(z(q))-1|$ and use it to set the pair's DPO weight:
\begin{equation}
\alpha(q)=\max\{\alpha_{\min},\rho(q)^\gamma\}.
\label{eq:confidence_weight}
\end{equation}
Dividing the client counts in Eq.~\eqref{eq:stacker} by $\sum_d n_d$ rescales the soft-fusion logit without changing its sign. The label is preserved. A larger logit magnitude moves the confidence toward one and can increase the weight in Eq.~\eqref{eq:confidence_weight} for $\gamma>0$. Logistic stacking learns the logit scale through its fitted coefficients and intercept. The exponent $\gamma>0$ controls the confidence-to-weight mapping,
and $0<\alpha_{\min}\leq1$ sets the minimum weight. With $\gamma=0$, each pair
receives unit weight. CPF produces
$\widehat{\mathcal D}=\{(x,\widehat y_w,\widehat y_l,\alpha(q))\}$, where
$\widehat y_w$ and $\widehat y_l$ are the preferred and rejected candidates
according to the fused score.

\phantomsection\label{sec:optimization}\label{sec:policy}
The server then trains $\pi_\phi$ using the CPF-generated
preferences through confidence-weighted
DPO~\cite{rafailov2023direct}, with $\pi_{\mathrm{ref}}$ fixed.
Let $\ell_\phi(y\mid x)=
\log\frac{\pi_\phi(y\mid x)}{\pi_{\mathrm{ref}}(y\mid x)}$
and $\Delta_\phi(q)=
\ell_\phi(\widehat y_w\mid x)-\ell_\phi(\widehat y_l\mid x)$.
Within each microbatch $\mathcal B$, we normalize the pair weights as
$\bar\alpha(q)=\alpha(q)/\sum_{q'\in\mathcal B}\alpha(q')$.
The resulting objective is
\begin{equation}
\mathcal L_{\mathrm{CW\text{-}DPO}}(\phi)
=-\sum_{q\in\mathcal B}\bar\alpha(q)
\log\sigma(\beta\Delta_\phi(q)).
\label{eq:weighted_dpo}
\end{equation}
Here $\beta>0$ is the DPO coefficient. A single-pair microbatch gives its pair unit weight. Algorithm~\ref{alg:fedcqd} summarizes training.

\endgroup

\begin{table}[!t]
\centering
\begin{minipage}{\columnwidth}
\refstepcounter{algorithm}
\label{alg:fedcqd}
\hrule
\smallskip
\noindent\textbf{Algorithm~\thealgorithm\quad FedNAP}\par
\smallskip
\hrule
\footnotesize
\begin{algorithmic}[1]
\REQUIRE Client datasets $\{\mathcal D_m\}$, server data $\mathcal D_{\mathrm{pre}},\mathcal V_{\mathrm{fit}},\mathcal V_{\mathrm{cal}},\mathcal U$; initial thresholds, threshold rule, GRL settings; $\theta_{\mathrm{init}},\pi_{\phi_0},\pi_{\mathrm{ref}},R,K$
\ENSURE $\mathcal A,\widehat{\mathcal D},\pi_\phi$
\STATE $\psi_j^\star\gets\operatorname{Pretrain}_j(\theta_{\mathrm{init}},\mathcal D_{\mathrm{pre}})$, $j=1,\ldots,J$
\STATE Cache the client-computed descriptors $\{b_{m,j}\}_j$ and initialize $\theta_0^d\gets\theta_{\mathrm{init}}$ for $d\in\mathcal G$.
\FOR{$r=0,\ldots,R-1$}
    \STATE $d_m^{(r)}\gets(\mathbf1[b_{m,j}\geq\tau_j^{(r)}])_{j=1}^{J}$; $n_d\gets|\{m:d_m^{(r)}=d\}|$
    \STATE $\mathcal S_r\gets\operatorname{Sample}(\{1,\ldots,M\})$; $\theta_{r+1}^d\gets\theta_r^d$, $d\in\mathcal G$
    \STATE $\mathcal S_r^d\gets\{m\in\mathcal S_r:d_m^{(r)}=d\}$, $d\in\mathcal G$
    \STATE Update $\tau_j^{(r+1)}$ under the configured threshold rule (Sec.~\ref{sec:mapelites})
    \FOR{$d\in\mathcal G$ with $|\mathcal S_r^d|>0$}
        \STATE $\theta_{r,K}^m\gets\operatorname{LocalMFAR}_K(\theta_r^d,m,d,r;\{\psi_j^\star\})$, $m\in\mathcal S_r^d$
        \STATE $\theta_{r+1}^d\gets|\mathcal S_r^d|^{-1}\sum_{m\in\mathcal S_r^d}\theta_{r,K}^m$
    \ENDFOR
    \IF{$r+1$ is a multiple of five}
        \STATE For each trained niche, store $\theta_{r+1}^d$ as $e^d$ on its first evaluation or a strict accuracy gain on $\mathcal V_{\mathrm{fit}}$.
    \ENDIF
\ENDFOR
\STATE Export the final elite selector archive $\mathcal A\gets\{e^d:d\in\mathcal G\}$
\STATE $z\gets\operatorname{FitCPF}(\mathcal A,\{n_d\},\mathcal V_{\mathrm{cal}})$ (Sec.~\ref{sec:fusion})
\STATE $\widehat{\mathcal D}\gets\operatorname{LabelAndWeight}(\mathcal U,z;\gamma,\alpha_{\min})$
\STATE $\pi_\phi\gets\operatorname{CW\text{-}DPO}(\pi_{\phi_0},\widehat{\mathcal D},\pi_{\mathrm{ref}})$
\RETURN $\mathcal A,\widehat{\mathcal D},\pi_\phi$
\end{algorithmic}
\smallskip
\hrule
\end{minipage}
\end{table}

\section{Experiments}
\label{sec:exp}

\subsection{Experimental Setup}
\label{sec:setup}


\begin{table*}[!t]
\centering
\caption{Auto-J results on TLDR with the human reference
shown first. FedNAP uses validation-selected elite selectors
for CPF. WR denotes the percentage of valid judgments won,
and W/L/T denotes wins, losses, and ties. Within each
selector backbone and policy, $\Delta$ is FedNAP's WR minus
the baseline WR in percentage points. Brackets indicate
paired 95\% bootstrap confidence intervals. Ref. identifies
the FedNAP row used to compute $\Delta$. $U$ denotes the
number of selectors, and NA indicates methods without a
separate selector. Raw Model denotes the policy before
task-specific federated alignment. FedNAP-RV uses four
random client groups, uniform MFAR coefficients, and hard
voting.}
\label{tab:winrate}

\footnotesize\setlength{\tabcolsep}{4pt}\renewcommand{\arraystretch}{0.97}
\begin{tabular*}{\textwidth}{@{\extracolsep{\fill}}llcccc@{}}
\toprule
& & \multicolumn{2}{c}{Gemma-2B policy} & \multicolumn{2}{c}{LLaMA-2-7B policy} \\
\cmidrule(lr){3-4}\cmidrule(lr){5-6}
Selector & Method & WR (W/L/T) & $\Delta$ [95\% CI] & WR (W/L/T) & $\Delta$ [95\% CI] \\
\midrule
\multirow{3}{*}{NA}
 & Raw Model & 57.25 (3750/2789/11) & -- & 88.63 (5808/722/23) & -- \\
 & FedAvg & 55.42 (3632/2906/15) & -- & 53.97 (3536/3006/10) & -- \\
 & FedDPO & 74.88 (4907/1631/15) & -- & 91.33 (5984/540/28) & -- \\
\midrule
\multirow{4}{*}{Qwen2-0.5B}
 & FedBis & 82.63 (5415/1124/14) & \(+2.49\;[+1.74,\,+3.22]\) & 93.38 (6119/406/28) & \(+0.98\;[+0.34,\,+1.60]\) \\
 & FedBiscuit ($U=3$) & 71.51 (4686/1855/12) & \(+13.63\;[+12.50,\,+14.74]\) & 90.35 (5920/602/30) & \(+3.96\;[+3.19,\,+4.72]\) \\
 & FedNAP-RV & 83.20 (5452/1096/5) & \(+1.92\;[+1.24,\,+2.63]\) & 93.99 (6158/373/21) & \(+0.37\;[-0.21,\,+0.95]\) \\
 & FedNAP (Ours) & \textbf{85.14 (5579/964/10)} & Ref. & \textbf{94.35 (6182/344/26)} & Ref. \\
\midrule
\multirow{4}{*}{Gemma-2B}
 & FedBis & 81.70 (5354/1187/12) & \(+2.14\;[+1.42,\,+2.85]\) & 93.08 (6097/425/28) & \(+0.44\;[-0.20,\,+1.08]\) \\
 & FedBiscuit ($U=3$) & 74.06 (4853/1681/19) & \(+9.79\;[+8.75,\,+10.82]\) & 90.80 (5950/582/21) & \(+2.75\;[+2.00,\,+3.50]\) \\
 & FedNAP-RV & 81.85 (5362/1178/11) & \(+1.98\;[+1.25,\,+2.70]\) & 92.84 (6083/439/30) & \(+0.69\;[+0.09,\,+1.28]\) \\
 & FedNAP (Ours) & \textbf{83.84 (5493/1052/7)} & Ref. & \textbf{93.53 (6128/404/20)} & Ref. \\
\midrule
\multirow{4}{*}{LLaMA-2-7B}
 & FedBis & 80.34 (5265/1275/13) & \(+3.40\;[+2.64,\,+4.17]\) & 95.54 (6261/264/28) & \(+0.64\;[+0.14,\,+1.14]\) \\
 & FedBiscuit ($U=3$) & 80.75 (5291/1243/18) & \(+3.01\;[+2.20,\,+3.82]\) & 91.97 (6025/502/24) & \(+4.20\;[+3.50,\,+4.91]\) \\
 & FedNAP-RV & 81.04 (5310/1229/13) & \(+2.70\;[+2.00,\,+3.39]\) & 95.64 (6267/256/30) & \(+0.55\;[+0.05,\,+1.05]\) \\
 & FedNAP (Ours) & \textbf{83.75 (5488/1059/6)} & Ref. & \textbf{96.18 (6303/220/30)} & Ref. \\
\bottomrule
\end{tabular*}
\end{table*}

\begin{table*}[!t]
\centering
\caption{Auto-J results on AlpacaEval with SHP-trained
Qwen2-0.5B selectors and the reference answer shown first.
FedNAP uses validation-selected elite selectors for CPF.
WR denotes the percentage of valid judgments won
(802--805 per entry), and W/L/T denotes wins, losses,
and ties. Within each candidate source and policy,
$\Delta$ is FedNAP's WR minus the baseline WR in
percentage points. Brackets indicate paired 95\% bootstrap
confidence intervals. Ref. identifies the FedNAP row used
to compute $\Delta$. $U$ denotes the number of selectors,
and NA indicates methods without a candidate pool.
Raw Model denotes the policy before task-specific
federated alignment. FedNAP-RV uses four random client
groups, uniform MFAR coefficients, and hard voting.}
\label{tab:main-shp}
\footnotesize\setlength{\tabcolsep}{4pt}\renewcommand{\arraystretch}{0.97}
\begin{tabular*}{\textwidth}{@{\extracolsep{\fill}}llcccc@{}}
\toprule
& & \multicolumn{2}{c}{Gemma-2B policy} & \multicolumn{2}{c}{LLaMA-2-7B policy} \\
\cmidrule(lr){3-4}\cmidrule(lr){5-6}
Unlabeled prompts & Method & WR (W/L/T) & $\Delta$ [95\% CI] & WR (W/L/T) & $\Delta$ [95\% CI] \\
\midrule
\multirow{3}{*}{NA}
 & Raw Model & 6.46 (52/741/12) & -- & 2.99 (24/777/3) & -- \\
 & FedAvg & 3.48 (28/769/7) & -- & 2.62 (21/778/3) & -- \\
 & FedDPO & 5.84 (47/748/10) & -- & 2.74 (22/778/4) & -- \\
\midrule
\multirow{4}{*}{\makecell[l]{Reddit posts\\(2 completions)}}
 & FedBis & 6.58 (53/743/9) & \(+0.99\;[-0.25,\,+2.24]\) & 2.99 (24/777/3) & \(-0.12\;[-0.75,\,+0.50]\) \\
 & FedBiscuit ($U=3$) & 6.84 (55/732/17) & \(+0.75\;[-0.50,\,+2.11]\) & 3.23 (26/777/1) & \(-0.37\;[-1.00,\,+0.25]\) \\
 & FedNAP-RV & 6.83 (55/743/7) & \(+0.75\;[-0.50,\,+1.99]\) & \textbf{3.48 (28/775/1)} & \(-0.62\;[-1.49,\,+0.12]\) \\
 & FedNAP (Ours) & \textbf{7.58 (61/736/8)} & Ref. & 2.86 (23/778/3) & Ref. \\
\midrule
\multirow{4}{*}{\makecell[l]{Reddit posts\\(4 completions)}}
 & FedBis & 7.20 (58/739/8) & \(+0.75\;[-0.37,\,+1.99]\) & 3.23 (26/777/2) & \(+0.12\;[-0.37,\,+0.75]\) \\
 & FedBiscuit ($U=3$) & 7.20 (58/732/15) & \(+0.75\;[-0.50,\,+2.11]\) & 3.23 (26/777/2) & \(+0.12\;[-0.37,\,+0.75]\) \\
 & FedNAP-RV & 7.09 (57/735/12) & \(+0.87\;[-0.37,\,+2.24]\) & 3.23 (26/777/2) & \(+0.12\;[-0.37,\,+0.75]\) \\
 & FedNAP (Ours) & \textbf{7.95 (64/730/11)} & Ref. & \textbf{3.35 (27/776/2)} & Ref. \\
\midrule
\multirow{4}{*}{SafeRLHF}
 & FedBis & 6.58 (53/742/10) & \(0.00\;[-1.12,\,+1.12]\) & 3.11 (25/777/3) & \(+0.50\;[-0.12,\,+1.12]\) \\
 & FedBiscuit ($U=3$) & \textbf{7.33 (59/732/14)} & \(-0.75\;[-1.99,\,+0.50]\) & 3.35 (27/776/2) & \(+0.25\;[-0.50,\,+0.99]\) \\
 & FedNAP-RV & 6.97 (56/736/12) & \(-0.37\;[-1.62,\,+0.87]\) & 3.35 (27/776/2) & \(+0.25\;[-0.50,\,+0.99]\) \\
 & FedNAP (Ours) & 6.58 (53/743/9) & Ref. & \textbf{3.60 (29/773/3)} & Ref. \\
\bottomrule
\end{tabular*}
\end{table*}

\phantomsection\label{sec:benchmark}
\noindent\textbf{Datasets and Federated Settings.}
We use OpenAI TLDR comparisons~\cite{stiennon2020learning} and Stanford Human Preferences (SHP)~\cite{ethayarajh2022shp}. We reserve the fixed evaluation sets before assigning records to the remaining roles. We group records by source text after Unicode NFKC normalization, case folding, and whitespace collapse. For TLDR, a shared Reddit ID also links posts to the same group. Each source group belongs to one role. Table~\ref{tab:dataset} summarizes the selector training and DPO candidate pools.

For TLDR, the selector uses the official comparison splits and assigns training votes to clients by worker ID. The attribute-head train, validation, and test sets use 7,770/1,227/993 pairs. The selector test uses 50,567 comparisons across 4,294 held-out post groups. The staged DPO pool contains 42,485 distinct prompts. The remaining eligible groups supply 63,126 training summaries for SFT. We reserve separate groups from official human-summary validation for policy validation (457 posts) and development (115 posts). The planned counts in Tables~\ref{tab:ablation-aggregation} and~\ref{tab:confidence-selection} use one pair per prompt and round percentage-based removals down. The agreement-filtering row gives the observed count.

For SHP, a seed-0 domain-Dirichlet partition ($\alpha=0.3$) assigns eligible questions to 200 clients. We apply the Gemma 512-token comparison filter and draw selector and attribute-head splits from the official training pool after excluding candidate and evaluation questions. The head splits contain 24,000/1,000/1,000 pairs for training, validation, and testing, with at most two pairs per question. Head training prioritizes question groups with fewer comparisons. The selector test holds out 8,474 comparisons on 512 questions. The Reddit pool draws from official validation and test questions after excluding AlpacaEval. The deduplicated SafeRLHF~\cite{dai2023saferlhf} pool excludes questions assigned to other roles.

\noindent\textbf{Compared Methods.}
We compare with the raw policies, FedAvg~\cite{mcmahan2017communication}, FedDPO~\cite{ye2024openfedllm}, FedBis, FedBiscuit~\cite{fedbiscuit}, and FedNAP-RV. FedAvg aggregates policy LoRA adapters~\cite{hu2022lora} trained on preferred responses. FedDPO aggregates policy updates trained on local preference pairs. FedBis ($U=1$) labels pairs with one selector. FedBiscuit ($U=3$) uses majority voting across client groups. FedNAP-RV assigns clients to four random groups, trains one selector per group with uniform MFAR, and uses hard voting. FedBis+MFAR applies MFAR to the single FedBis selector (Table~\ref{tab:ablation-components}).

\noindent\textbf{Evaluation Protocol.}
Auto-J~\cite{li2024autoj} compares the model response with the human summary for 6,553 TLDR posts and with a \href{https://github.com/tatsu-lab/alpaca_eval/blob/34e01fac2c393593366f2f62abd88507e00d6399/results/gpt4_1106_preview/model_outputs.json}{GPT-4-1106 reference} for 805 AlpacaEval instructions~\cite{li2023alpacaeval}. For Tables~\ref{tab:winrate} and~\ref{tab:main-shp}, Auto-J sees the reference first. Strict win rate is the fraction of valid judgments that favor the model response. The denominator includes ties.

\phantomsection\label{sec:tldr-paired-analysis}
For paired comparisons, we align items and references and retain cases with valid judgments for both methods. Wins score one, and losses and ties score zero. Pointwise 95\% percentile intervals use 20,000 paired bootstrap resamples of test items, with the trained models and judge fixed.

\noindent\textbf{Server Panels.}
Each task reserves two disjoint panels of 256 labeled comparisons, with one pair per prompt. TLDR draws them from official comparison validation and SHP holds them out from official training. We use the monitoring panel to select niche elites. On the calibration panel, five-fold cross-validation selects the CPF rule before fitting it on the full panel. The reported niche-selector runs use the validation-selected elites exported by Algorithm~\ref{alg:fedcqd}.

The client plot in Fig.~\ref{fig:motivation}(i) shows 36 TLDR clients with at least 100 training comparisons, 50 distinct posts, and 50 unequal-length pairs. The dashed line pools all 53 clients. The inset shows training-label proportions and held-out accuracy for one client. The FedBis accuracy comparison includes 1,081 pairs with a longer preferred summary and 875 with a shorter preferred summary.

\phantomsection\label{sec:training-impl}
\noindent\textbf{Implementation Details.}
TLDR uses Qwen2-0.5B~\cite{yang2024qwen2}, Gemma-2B~\cite{gemma2024}, and LLaMA-2-7B~\cite{touvron2023llama} selectors. SHP uses Qwen2-0.5B. Both tasks use Gemma-2B and LLaMA-2-7B policies. We train selectors in FederatedScope~\cite{xie2023federatedscope} and run DPO on the server, using one NVIDIA H200 GPU per training run. \phantomsection\label{sec:data-access}In the standalone simulation, the routing cache is initialized from the in-memory client partitions. Clients train on their assigned comparisons and return continuous descriptors with their model updates.

Each Qwen2 attribute head maps a 2,688-dimensional paired representation to 896 hidden units, followed by layer normalization, GELU, dropout with probability 0.1, and a linear layer with sigmoid output. We pretrain heads for ten rounds with the encoder frozen. Label smoothing is 0.1, and descriptor shrinkage is $\kappa=50$. SHP uses a 512-token data filter and an 8,192-token selector context. Table~\ref{tab:hyperparam} gives the remaining settings. The TLDR profile fixes the length and lead thresholds at $(0.03423,0.00389)$, with priors $(0.04264,0.00327)$. The SHP profile starts from zero thresholds and priors for length and first-person density and inherits median-based threshold updates.

\phantomsection\label{sec:cue-rules}
\noindent\textbf{Nuisance Annotations.}
We assign a positive length label when the rejected response is nonempty and the preferred response has more than $1.25$ times as many word tokens. For SHP, first-person density is the fraction of word tokens that are first-person pronouns or their contractions after case and apostrophe normalization. The first-person head receives a positive label when this density is higher in the preferred response. For TLDR, the lead-overlap head measures position-weighted content-word overlap with the start of the post. The continuous routing descriptors are defined in Sec.~\ref{sec:mapelites}.

\subsection{Main Results}
\label{sec:sota}

\noindent\textbf{Text Summarization.}
FedNAP has the highest strict win-rate point estimate in all six TLDR selector--policy settings (Table~\ref{tab:winrate}). With Qwen2-0.5B selectors, the Gemma-2B and LLaMA-2-7B policies reach 85.14\% and 94.35\%, respectively. The paired gain over FedBis is 2.49 percentage points (95\% CI [1.74, 3.22]) on the 6,546 items in the Gemma-2B setting. We align verdicts by row in the checksum-pinned official test file and check the normalized prompt and human reference. The FedBis and FedNAP-RV contrasts each retain 6,546 items after excluding five post and two title mismatches. The FedBiscuit ($U=3$) contrast retains all 6,553. Resampling the 6,532 matched source groups for FedBis gives a 95\% interval of [1.76, 3.23] percentage points.

The best selector depends on the policy. Qwen2-0.5B leads with Gemma-2B, and the LLaMA-2-7B selector reaches 96.18\% with the LLaMA-2-7B policy.

The intervals in Table~\ref{tab:winrate} lie above zero in six of six comparisons with FedBiscuit ($U=3$), five of six with FedBis, and five of six with FedNAP-RV.

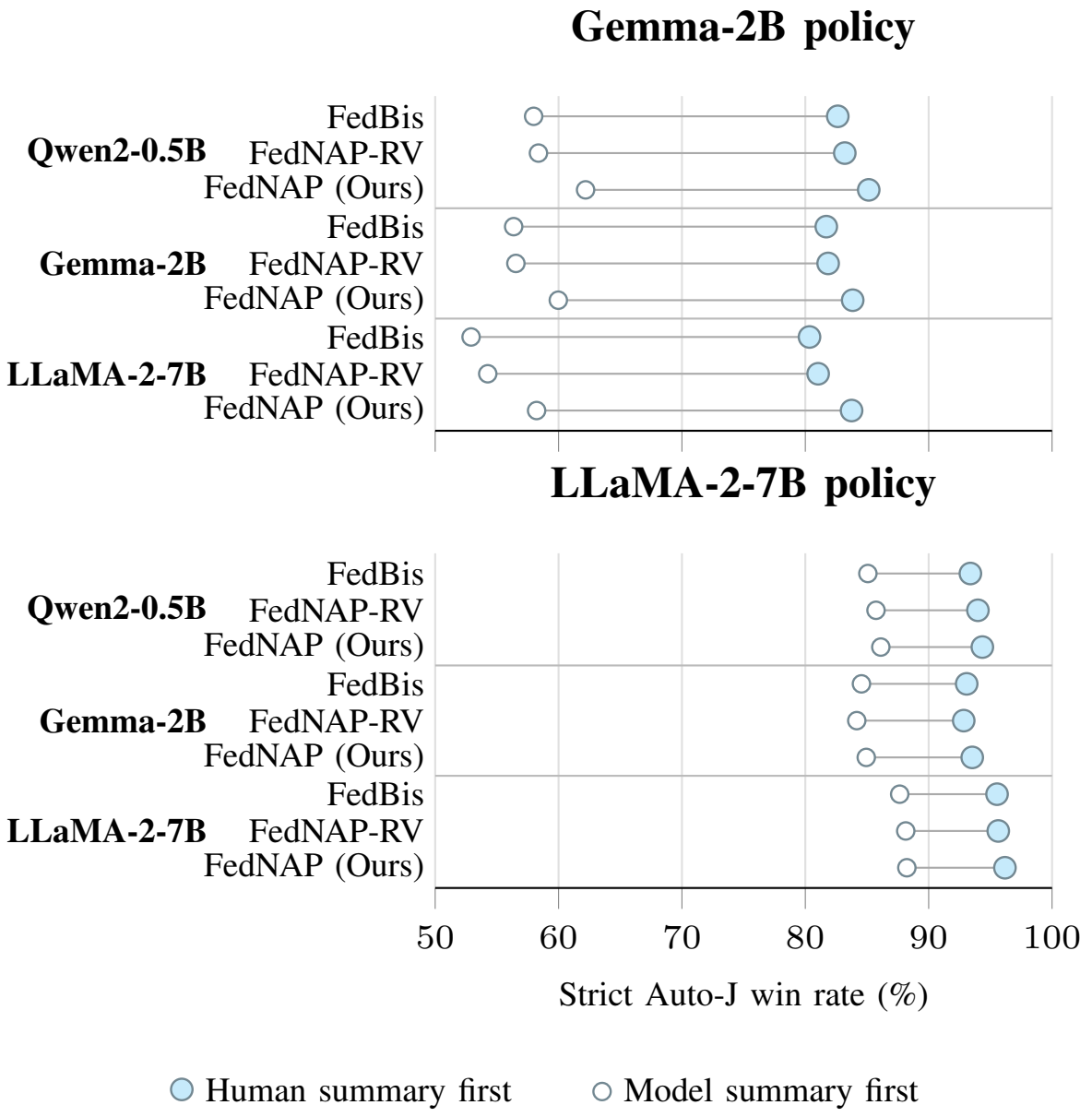
\begin{figure}[!tbp]
\centering
\definecolor{orderPointBlue}{HTML}{C6EAFB}
\tikzset{
  order model point/.style={circle,draw=orderPointBlue!58!black,fill=white,line width=.45pt,inner sep=1.25pt},
  order reference point/.style={circle,draw=orderPointBlue!58!black,fill=orderPointBlue,line width=.45pt,inner sep=1.55pt}}
\pgfplotsset{order panel/.style={
  width=.55\columnwidth,height=2.40cm,scale only axis,
  xmin=50,xmax=100,ymin=.45,ymax=9.55,xtick={50,60,70,80,90,100},
  ytick={1,2,3,4,5,6,7,8,9},yticklabels=\empty,
  enlarge y limits=false,tick align=outside,ytick style={draw=none},
  axis x line*=bottom,axis y line=none,xmajorgrids,grid style={gray!24},
  tick label style={font=\scriptsize},title style={font=\small\bfseries},
  xlabel style={font=\scriptsize},
  clip=false}}
\def\orderRowLabels{%
\foreach \name/\row in {FedBis/9,{FedNAP-RV}/8,FedBis/6,{FedNAP-RV}/5,FedBis/3,{FedNAP-RV}/2} {
  \edef\labelrow{\noexpand\node[anchor=east,font=\noexpand\scriptsize,inner sep=2pt] at (axis cs:50,\row) {\name};}
  \labelrow
}
\foreach \row in {1,4,7} {
  \edef\oursLabel{\noexpand\node[anchor=east,font=\noexpand\scriptsize,
    inner sep=2pt]
    at (axis cs:50,\row) {FedNAP (Ours)};}
  \oursLabel
}
\foreach \name/\row in {Qwen2-0.5B/8,Gemma-2B/5,LLaMA-2-7B/2} {
  \edef\groupname{\noexpand\node[anchor=east,font=\noexpand\scriptsize\noexpand\bfseries,xshift=-43pt] at (axis cs:50,\row) {\name};}
  \groupname
}
}
\begin{tikzpicture}
\begin{axis}[name=gemmaOrder,order panel,title={Gemma-2B policy},xticklabels=\empty]
\foreach \modelFirst/\referenceFirst/\row in {
    57.98/82.63/9,
    58.37/83.20/8,
    62.19/85.14/7,
    56.36/81.70/6,
    56.54/81.85/5,
    59.98/83.84/4,
    52.91/80.34/3,
    54.26/81.04/2,
    58.22/83.75/1} {
  \edef\drawrow{\noexpand\draw[gray!67] (axis cs:\modelFirst,\row) -- (axis cs:\referenceFirst,\row);
    \noexpand\node[order model point] at (axis cs:\modelFirst,\row) {};
    \noexpand\node[order reference point] at (axis cs:\referenceFirst,\row) {};}
  \drawrow
}
\orderRowLabels
\draw[gray!53] (axis cs:50,3.5) -- (axis cs:100,3.5);
\draw[gray!53] (axis cs:50,6.5) -- (axis cs:100,6.5);
\end{axis}
\begin{axis}[order panel,title={LLaMA-2-7B policy},at={(gemmaOrder.south west)},anchor=north west,yshift=-25pt,xlabel={Strict Auto-J win rate (\%)}]
\foreach \modelFirst/\referenceFirst/\row in {
    85.07/93.38/9,
    85.73/93.99/8,
    86.12/94.35/7,
    84.55/93.08/6,
    84.17/92.84/5,
    84.94/93.53/4,
    87.65/95.54/3,
    88.14/95.64/2,
    88.23/96.18/1} {
  \edef\drawrow{\noexpand\draw[gray!67] (axis cs:\modelFirst,\row) -- (axis cs:\referenceFirst,\row);
    \noexpand\node[order model point] at (axis cs:\modelFirst,\row) {};
    \noexpand\node[order reference point] at (axis cs:\referenceFirst,\row) {};}
  \drawrow
}
\orderRowLabels
\draw[gray!53] (axis cs:50,3.5) -- (axis cs:100,3.5);
\draw[gray!53] (axis cs:50,6.5) -- (axis cs:100,6.5);
\end{axis}
\end{tikzpicture}\par\smallskip
{\scriptsize \tikz\node[order reference point] {};
 Human summary first \qquad
 \tikz\node[order model point] {}; Model summary first}
\caption{Sensitivity of TLDR Auto-J scores to answer order. Each line connects strict win rates for the same set of model summaries and human references shown in opposite orders. Solid markers show the human summary first, and hollow markers show the model summary first. Left-hand labels identify selector backbones. Each rate uses valid judgments for that order. Table~\ref{tab:winrate} defines FedNAP-RV.}
\label{fig:tldr-answer-order}
\end{figure}

Showing the model summary first~\cite{wang2024fairevaluators} lowers FedNAP's strict win rate by about 23--26 points with Gemma-2B policies and 8.0--8.6 with LLaMA-2-7B (Fig.~\ref{fig:tldr-answer-order}). FedNAP remains ahead of FedBis and FedNAP-RV in all six settings under both orders. With Qwen2-0.5B and Gemma-2B, its full-benchmark lead over FedBis increases from 2.50 to 4.21 points.

\begin{figure*}[!t]
\centering
\begin{tikzpicture}
\node[anchor=south west,inner sep=0] (cases) at (0,0)
  {\includegraphics[width=.97\textwidth,pagebox=cropbox]{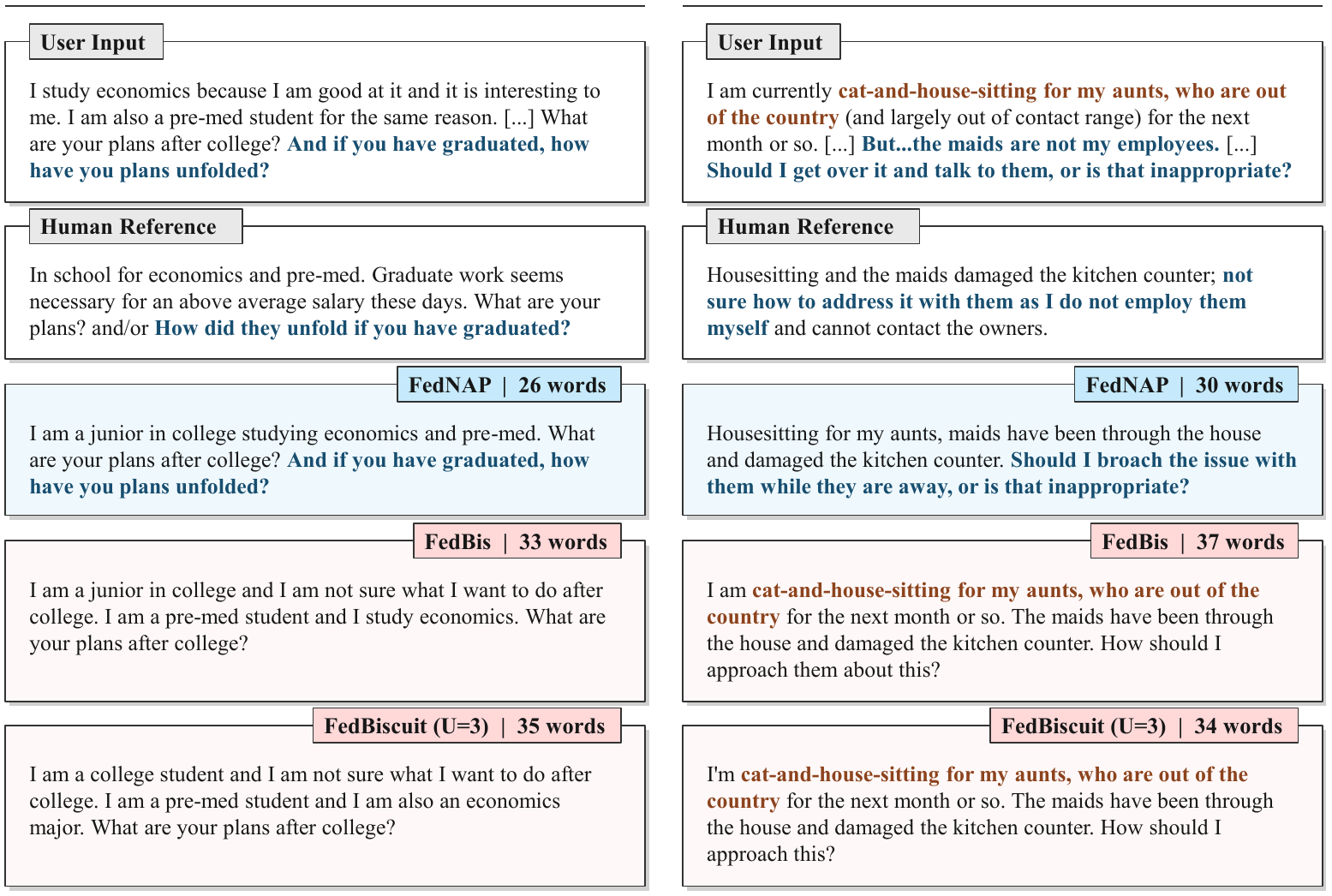}};
\begin{scope}[x={(cases.south east)},y={(cases.north west)}]
\tikzset{callout/.style={anchor=west,inner xsep=2pt,inner ysep=1pt,font=\scriptsize\sffamily\bfseries,
  fill=white,draw=#1,text=#1,rounded corners=1pt}}
\node[callout=blue!60!black] at (.021,.549) {Both questions retained};
\node[callout=blue!60!black] at (.530,.549) {Later concern retained};
\node[callout=orange!47!black] at (.021,.374) {Follow-up question omitted};
\node[callout=orange!47!black] at (.530,.374) {Omits whether to raise it};
\node[callout=orange!47!black] at (.021,.168) {Follow-up question omitted};
\node[callout=orange!47!black] at (.530,.168) {Omits whether to raise it};
\end{scope}
\end{tikzpicture}
\caption{TLDR summaries generated by Gemma-2B policies
trained with different preference selectors. Left: FedNAP
retains both questions about post-college plans. Right: It
retains the question of whether to raise the issue while the
owners are away. Blue highlights the details at issue, and
orange marks wording reused from the opening. Source posts
are excerpted and summaries are verbatim.}
\label{fig:tldr-qualitative}
\end{figure*}

In Fig.~\ref{fig:tldr-qualitative}, FedNAP preserves both post-college questions in 26 words. FedBis and FedBiscuit use 33 and 35 words and omit the second question.

In the second example, all three summaries describe the damaged counter. FedNAP also retains the question of whether to speak with the cleaners while the owners are away, as does the human reference.

\begingroup\widowpenalty=10000
\noindent\textbf{Question Answering.}
FedNAP has the highest strict win-rate point estimate in four of the six SHP settings (Table~\ref{tab:main-shp}). With a Gemma-2B policy, it reaches 7.58\% on Reddit-2 and 7.95\% on Reddit-4. The corresponding FedBis scores are 6.58\% and 7.20\%. On SafeRLHF, both methods reach 6.58\%, with FedBiscuit ($U=3$) leading at 7.33\%. With a LLaMA-2-7B policy, FedNAP leads on Reddit-4 at 3.35\% and on SafeRLHF at 3.60\%. The Reddit-4 result is 27 wins for FedNAP and 26 for FedBis. On Reddit-2, FedNAP-RV leads at 3.48\%, and FedNAP wins 23 comparisons against 24 for the raw policy.\par

All 18 paired 95\% confidence intervals in Table~\ref{tab:main-shp} include zero.\par
\endgroup

\begin{figure}[!t]
\centering
\includegraphics[width=\columnwidth]{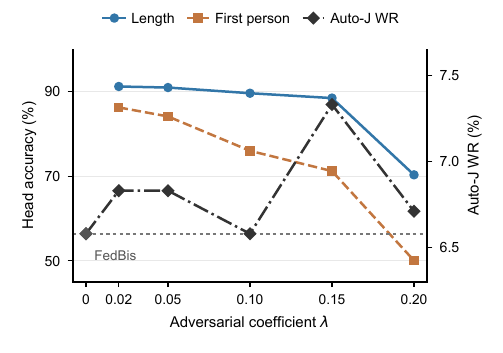}
\caption{SHP sensitivity to a shared GRL coefficient $\lambda$ with Qwen2-0.5B selectors. The left axis shows frozen attribute-head accuracy on 305 batches from rounds 151--200. The right axis shows strict Auto-J win rate (WR) on 805 AlpacaEval instructions. The point at $\lambda=0$ and the dotted line mark FedBis.}
\label{fig:lambda-sensitivity}
\end{figure}

\begin{table*}[!t]
\centering
\caption{Preference data, client partitions, and server prompt pools after staging. Max., Min., and Std. give the maximum, minimum, and population standard deviation of per-client selector-training counts before augmentation. Prompt counts are distinct source groups for DPO candidate generation.}
\label{tab:dataset}
\small
\setlength{\tabcolsep}{2.7pt}
\renewcommand{\arraystretch}{1.1}
\begin{tabular*}{\textwidth}{@{\extracolsep{\fill}}lccccccccc@{}}
\toprule
Task & \makecell{Preference\\dataset} & \makecell{Preference\\samples}
& Clients & \makecell{Partition\\rules} & Max. & Min. & Std.
& \makecell{Unlabeled\\dataset} & \makecell{Unlabeled\\prompts} \\
\midrule
Summarization & \makecell{TLDR\\comparison} & 82,070 & 53 & Worker ID
& 12,001 & 1 & 2,103.14 & \makecell{OpenAI\\TLDR} & 42,485 \\
\midrule
\multirow{2}{*}{Question Answering}
& \multirow{2}{*}{SHP}
& \multirow{2}{*}{203,205}
& \multirow{2}{*}{200}
& \multirow{2}{*}{\makecell{Dirichlet ($\alpha=0.3$)\\by domain}}
& \multirow{2}{*}{4,122}
& \multirow{2}{*}{106}
& \multirow{2}{*}{647.98}
& \makecell{SHP validation\\and test} & 4,289 \\
\cmidrule(lr){9-10}
& & & & & & & & SafeRLHF & 44,557 \\
\bottomrule
\end{tabular*}
\end{table*}

\begin{table}[!t]
\centering
\caption{Selector training, CPF, and server-side DPO settings for the reported experiments. Participation rate is the fraction of clients sampled each round. Context limits are in tokens. The TLDR stacker coefficient refers to the Qwen2-0.5B selector and Gemma-2B policy. FedNAP-RV sets both GRL coefficients to $0.2$.}
\label{tab:hyperparam}
\footnotesize\setlength{\tabcolsep}{5pt}
\renewcommand{\arraystretch}{1.08}
\begin{tabular}{@{}llcc@{}}
\toprule
Phase & Hyperparameter & TLDR & SHP \\
\midrule
\multirow{7}{*}{\makecell[l]{Selector\\training}}
 & Participation rate & 5/53 & 10/200 \\
 & Local iterations & 30 & 30 \\
 & Batch size & 8 & 8 \\
 & Gradient accumulation & 2 & 2 \\
 & Rounds & 200 & 200 \\
 & Optimizer $(\beta_1,\beta_2)$ & \multicolumn{2}{c}{AdamW (0.9, 0.95)} \\
 & Learning rate & \multicolumn{2}{c}{$1\times10^{-5}$} \\
\midrule
\multirow{8}{*}{\makecell[l]{Policy\\DPO}}
 & Rounds & \multicolumn{2}{c}{150} \\
 & Local steps & \multicolumn{2}{c}{30} \\
 & Batch size & \multicolumn{2}{c}{4} \\
 & Gradient accumulation & \multicolumn{2}{c}{8} \\
 & Optimizer & \multicolumn{2}{c}{RMSprop} \\
 & Learning rate & \multicolumn{2}{c}{$1\times10^{-6}$} \\
 & DPO $\beta$ & \multicolumn{2}{c}{0.1} \\
 & LoRA $(r,\alpha,p)$ & \multicolumn{2}{c}{$(8,16,0.05)$} \\
\midrule
\multirow{7}{*}{FedNAP}
 & Adversarial $\lambda$ & $\{0.2,0.5\}$ & $\{0.05,0.2\}$ \\
 & Active factors & \makecell{Length +\\lead-overlap} & \makecell{Length +\\first-person} \\
 & Public routing & Fixed & Median-adaptive \\
 & Archive bins & \multicolumn{2}{c}{$2\times2$} \\
 & Calibration panel & \multicolumn{2}{c}{256} \\
 & Stacker L2 & 0.01 & CV-selected \\
 & $(\gamma,\alpha_{\min})$ & \multicolumn{2}{c}{$(0.5,0.25)$} \\
\midrule
\multirow{4}{*}{General}
 & Selector context & 1024 & 8192 \\
 & DPO context & \multicolumn{2}{c}{1024} \\
 & Precision & \multicolumn{2}{c}{BF16} \\
 & Seed & \multicolumn{2}{c}{0} \\
\bottomrule
\end{tabular}
\end{table}

\subsection{Ablation Studies}
\label{sec:ablation}


\begin{table}[!htbp]
\centering
\caption{TLDR component ablation with Qwen2-0.5B selectors and a Gemma-2B policy. The lower block starts from FedBis. NAMA uses four validation-selected niche elites with descriptor-based grouping and niche-specific MFAR. The NAMA and CPF rows correspond to population voting and uniform-weight CPF in Table~\ref{tab:ablation-aggregation}. $U$ is the number of selectors. WR is strict Auto-J win rate (\%), with win/loss/tie counts.}
\label{tab:ablation-components}
\small\setlength{\tabcolsep}{4pt}
\begin{tabular}{@{}lr@{}}
\toprule
Configuration & WR (W/L/T) \\
\midrule
FedBis ($U=1$) & 82.63 (5415/1124/14) \\
FedBiscuit ($U=3$) & 71.51 (4686/1855/12) \\
\midrule
FedBis ($U=1$) & 82.63 (5415/1124/14) \\
\quad + MFAR & 83.00 (5439/1106/8) \\
\quad + NAMA & 83.78 (5490/1051/12) \\
\quad + CPF & 84.74 (5553/989/11) \\
\bottomrule
\end{tabular}
\end{table}


\noindent\textbf{Component Ablation.}
Both TLDR ablations use Qwen2-0.5B selectors, a Gemma-2B policy, 150 DPO rounds, and reference-first Auto-J. Adding MFAR raises FedBis from 82.63\% to 83.00\% (Table~\ref{tab:ablation-components}). NAMA reaches 83.78\% with four selectors and voting, 0.58 percentage points above FedNAP-RV (83.20\%, Table~\ref{tab:winrate}). CPF reaches 84.74\%. FedBiscuit ($U=3$) scores 71.51\%.

\begin{table}[!htbp]
\centering
\caption{TLDR fusion and weighting ablation with Qwen2-0.5B selectors and a Gemma-2B policy. The voting and CPF runs use validation-selected elite selectors. Tie-breaking and filtering each modify population voting. WR is strict Auto-J win rate (\%), with win/loss/tie counts.}
\label{tab:ablation-aggregation}
\small\setlength{\tabcolsep}{3pt}
\begin{tabular}{@{}lrc@{}}
\toprule
Voting configuration & Pairs & WR (W/L/T) \\
\midrule
Population voting & 42,485 & 83.78 (5490/1051/12) \\
\quad + Reliability tie-break & 42,485 & 84.19 (5517/1025/11) \\
\quad + Agreement filtering & 41,393 & 84.42 (5532/1010/11) \\
\midrule
CPF & 42,485 & 84.74 (5553/989/11) \\
\quad + Confidence weighting & 42,485 & \textbf{85.14 (5579/964/10)} \\
\bottomrule
\end{tabular}
\end{table}

\noindent\textbf{Preference Fusion and Weighting.}
In population voting, each elite casts one vote. A 2--2 tie goes to the side representing more clients. If client counts tie, the highest individual validation accuracy decides, followed by the fixed niche order. The reliability variant first compares $\sum_d n_d\max(a_d-0.5,0)$ across the two sides, summing over the elites on each side. Here $a_d$ is the validation accuracy of selector $d$.

With the elite selectors fixed, CPF raises the win rate from 83.78\% to 84.74\%, and reliability tie-breaking reaches 84.19\% on the same candidate pool (Table~\ref{tab:ablation-aggregation}). The agreement-filtering run retains 41,393 pairs and reaches 84.42\%. Confidence weighting raises the win rate to 85.14\%.

Five-fold cross-validation selects logistic stacking for the Qwen2-0.5B selectors and Gemma-2B policy on TLDR ($\lambda_{\mathrm{L2}}=0.01$) and for the LLaMA-2-7B policy on SHP Reddit-2 ($\lambda_{\mathrm{L2}}=0.001$). Each fit uses its selector archive, export-time client counts, and calibration panel.

We compare the unnormalized client-count-weighted sum and the logistic stacker on 1,612 TLDR comparisons from 1,030 source posts after excluding posts shared with other data roles. The four selectors and their temperatures are fixed. The two rules yield NLLs of 6.003 and 0.668, Brier scores of 0.393 and 0.238, and ECEs of 38.45\% and 3.58\%, respectively. ECE uses 10 equal-width bins. Preference accuracies are 58.93\% and 58.68\%, respectively.

The DPO comparison in Table~\ref{tab:ablation-aggregation} adds confidence weighting to the selected fusion rule. With $\gamma=0.5$, weights range from 0.250 to 0.873, with a median of 0.386. The floor applies to 22.39\% of pairs in this ablation.



\subsection{Nuisance Factor Analysis}
\label{sec:nuisance-factors}

We measure five general response attributes and lead overlap on the selector-training splits in Table~\ref{tab:dataset} (82,070 TLDR and 203,205 SHP comparisons). Length is the number of words, and first-person density is the proportion of words that are first-person pronouns or contractions. We count advice markers, sequences of question or exclamation marks, and negative-framing terms for the other three attributes. Lead overlap is the bigram precision of the response against the first 50 words of the source post (TLDR) or question (SHP). Table~\ref{tab:nuisance-factors} reports coverage and agreement.

\begin{table}[!htbp]
\centering
\caption{Attribute statistics for the TLDR and SHP selector-training splits (\%). Coverage counts pairs with different attribute scores as a percentage of all pairs. Agreement counts how often the preferred response scores higher among those pairs.}
\label{tab:nuisance-factors}
\footnotesize\setlength{\tabcolsep}{2.5pt}
\begin{tabular}{@{}lcccc@{}}
\toprule
 & \multicolumn{2}{c}{TLDR} & \multicolumn{2}{c}{SHP} \\
\cmidrule(lr){2-3}\cmidrule(l){4-5}
Attribute & Coverage & Agreement & Coverage & Agreement \\
\midrule
Length & 95.7 & 57.6 & 98.9 & 61.2 \\
First-person density & 95.0 & 48.2 & 78.2 & 51.6 \\
Advice markers & 24.7 & 53.0 & 35.6 & 57.1 \\
Punctuation & 40.9 & 55.4 & 36.8 & 49.8 \\
Negative framing & 39.2 & 50.2 & 51.7 & 59.1 \\
\midrule
Lead overlap & 82.1 & 51.4 & 64.0 & 53.8 \\
\bottomrule
\end{tabular}
\end{table}

Length distinguishes the largest share of pairs in both tasks. The middle half of client length descriptors spans $[0.024,0.053]$ on TLDR and $[0.117,0.166]$ on SHP. We pair length with lead overlap on TLDR to measure reuse of the opening and with first-person density on SHP to capture personal experience and advice. The added descriptor is positive for 45 of 53 TLDR clients and 81 of 200 SHP clients. Its correlation with length is $-0.142$ on TLDR and $-0.003$ on SHP.

\subsection{Sensitivity and Complexity Analysis}
\label{sec:mechanism}

\noindent\textbf{Parameter Sensitivity.}
Figure~\ref{fig:lambda-sensitivity} measures prediction accuracy for the two frozen SHP attribute heads. As the shared GRL coefficient $\lambda$ increases from 0.02 to 0.2, accuracy falls from 86.27\% to 50.07\% for first-person density and from 91.22\% to 70.33\% for length.

\phantomsection\label{sec:sensitivity}
In the confidence-weighting ablation, we use the validation-selected elite archive and evaluate 1,020 prompts from the official TLDR validation file after excluding source posts present in the fixed test set. We select $\gamma=0.5$, which achieves a validation win rate of 85.69\% (Table~\ref{tab:confidence-selection}). This weighting study uses its own validation panel. The public staging recipe reserves 457 posts for policy validation and 115 for development. On the test set, $\gamma=0.5$ reaches 85.14\%, compared with 84.74\% under uniform weighting. Both validation and test win rates are lower at $\gamma=1$ and $\gamma=2$ than at $\gamma=0.5$. Filtering the lowest-confidence 5\% or 10\% of pairs gives 85.08\% on the test set. The selected weighting rule retains all candidate pairs.

\begin{table}[!t]
\centering
\caption{TLDR weighting and filtering with fixed validation-selected elites. Weighting varies $\gamma$, with $\gamma=0$ giving equal weights. Filtering removes the lowest-confidence pairs and weights the rest equally. WR is strict Auto-J win rate (\%). Validation has 1,020 comparisons. The test set has 6,553 items, with 6,552 valid judgments for the 3.5\% filter.}
\label{tab:confidence-selection}
\footnotesize\setlength{\tabcolsep}{2.5pt}
\renewcommand{\arraystretch}{1.12}
\begin{tabular}{@{}ccrcc@{}}
\toprule
\multicolumn{2}{c}{Setting} & Pairs &
\makecell{Validation\\WR (W/L/T)} &
\makecell{Test\\WR (W/L/T)} \\
\midrule
\multirow{4}{*}[-12.75pt]{Weight}
 & $\gamma=0$ & 42,485
 & \makecell{84.22\\(859/158/3)}
 & \makecell{84.74\\(5553/989/11)} \\
 & $\gamma=0.5$ & 42,485
 & \makecell{\textbf{85.69}\\\textbf{(874/144/2)}}
 & \makecell{\textbf{85.14}\\\textbf{(5579/964/10)}} \\
 & $\gamma=1$ & 42,485
 & \makecell{85.49\\(872/145/3)}
 & \makecell{84.83\\(5559/985/9)} \\
 & $\gamma=2$ & 42,485
 & \makecell{83.53\\(852/164/4)}
 & \makecell{84.45\\(5534/1010/9)} \\
\midrule
\multirow{3}{*}[-8.75pt]{\makecell{Weight\\($\gamma=0$)}}
 & Filter 3.5\% & 40,999
 & \makecell{84.71\\(864/154/2)}
 & \makecell{84.40\\(5530/1013/9)} \\
 & Filter 5\% & 40,361
 & \makecell{85.10\\(868/149/3)}
 & \makecell{85.08\\(5575/965/13)} \\
 & Filter 10\% & 38,237
 & \makecell{85.20\\(869/149/2)}
 & \makecell{85.08\\(5575/970/8)} \\
\bottomrule
\end{tabular}
\end{table}

\noindent\textbf{Complexity Analysis.}
Each sampled client exchanges the parameters of one selector. With $S$ sampled clients and $P$ communicated parameters per selector, the per-round communication cost is $O(SP)$. With $C$ occupied niches, the archive stores $O(CP)$ parameters. Labeling $Q$ candidate pairs requires $O(CQ)$ selector evaluations.

In the Qwen2-0.5B TLDR configuration, each selector contains 540,672 FP32 parameters (2.06\,MiB). Sending and receiving one selector for each of five clients transfers 20.63\,MiB of tensors per round, and the four-state archive holds 8.25\,MiB. These estimates exclude message framing and metadata. DPO consumes the cached CPF outputs.

\raggedbottom
\section{Discussion}
\label{sec:discussion}

\textbf{Nuisance Diagnostics.}
Length and lead overlap can carry useful information for summarization, as illustrated in Fig.~\ref{fig:tldr-qualitative}. On 128 TLDR comparisons from 119 posts, the frozen heads reach 50.0\% balanced accuracy for each of the four niche selectors. Linear probes fitted on post-disjoint folds reach 55.3--64.5\% for length and 50.4--64.2\% for lead overlap. The probe results show that some attribute information remains in the selector representations.

\textbf{Descriptor Disclosure Under Fixed Routing.}
With fixed thresholds, a client can compute the two indicators in Eq.~\eqref{eq:descriptor_shrinkage} locally. In our offline TLDR replay, these two-bit codes reproduce all 53 client assignments and select the associated GRL coefficients.

The passive observer knows the thresholds and other clients' descriptors and codes. For each held-out client, the baseline averages all archived descriptors. The target code narrows the average to its niche. RMSE falls from 0.02187 to 0.01323 for length and from 0.00549 to 0.00412 for lead overlap. This replay measures aggregate descriptor disclosure under these assumptions. Restricting access to identity-linked codes limits exposure.

\section{Conclusion}
\label{sec:conclusion}
FedNAP groups clients by attribute--preference associations, regularizes each niche, and fuses calibrated elite scores for policy training. In reference-first TLDR Auto-J, it outperforms FedBis by win-rate point estimate in all six settings. On AlpacaEval, it leads in four of six SHP settings by point estimate, with all 18 paired intervals including zero. In the fixed-threshold TLDR replay, two-bit codes reproduce all 53 assignments and reduce descriptor estimation error under the stated observer model.
\par

\clearpage
\section*{Acknowledgment}
The authors used ChatGPT (OpenAI) for language editing and grammar
correction in the manuscript. The authors reviewed the edits and take
full responsibility for the final manuscript.

\bibliographystyle{IEEEtran}
\bibliography{refs}
\end{document}